\documentclass[preprint,12pt]{elsarticle}

\usepackage[colorlinks=true,linkcolor=blue,urlcolor=blue,citecolor=blue]{hyperref}
\usepackage{amssymb}
\usepackage{amsmath}
\usepackage{cleveref}
\usepackage{color}
\usepackage{url}
\usepackage{tcolorbox}
\usepackage{tabularx}
\usepackage{colortbl}
\usepackage{float}

\usepackage{algorithm}
\usepackage{algpseudocode}
\usepackage[margin=1in]{geometry}
\usepackage{tabularx}
\usepackage{booktabs}

\definecolor{green}{HTML}{44AA99}
\definecolor{yellow}{HTML}{DDCC77}
\definecolor{blue}{HTML}{88CCEE}
\definecolor{Blue}{HTML}{0000ff}
\definecolor{red}{HTML}{CC6677}
\definecolor{darkred}{HTML}{DC3220}

\usepackage{xcolor}
\definecolor{rankgreen}{RGB}{16, 124, 45}
\definecolor{rankblue}{RGB}{31, 95, 160}
\definecolor{rankred}{RGB}{185, 28, 28}

\usepackage{array}
\usepackage{listings}
\usepackage[T1]{fontenc}
\usepackage{multirow}
\usepackage{mwe}
\usepackage[export]{adjustbox}
\usepackage{tabularray}

\usepackage{xcolor}
\usepackage{array}

\definecolor{correctgreen}{RGB}{0,150,0}
\definecolor{incorrectred}{RGB}{220,0,0}

\newcommand{\correct}[1]{\textcolor{correctgreen}{#1}}
\newcommand{\incorrect}[1]{\textcolor{incorrectred}{#1}}

\journal{}

\begin{document}

\begin{frontmatter}


\title{Algorithmic Accuracy or Popular Parroting? 
Large Language Models and Crowd Bias in the FIFA World Cup 2026}

\author[label1]{Nouar AlDahoul\texorpdfstring{\corref{cor1}}{}}\ead{naa9497@nyu.edu}


\cortext[cor1]{Corresponding author.}

\author[label2]{Hezerul Abdul Karim\texorpdfstring{\corref{cor1}}{}}\ead{hezerul@mmu.edu.my}

\author[label3]{Myles Joshua Toledo Tan}

\affiliation[label1]{organization=Computer Science Department, New York University Abu Dhabi, country=UAE}

\affiliation[label2] {organization=Centre for Image and Vision Computing, Faculty of Artificial Intelligence and Engineering, Multimedia University, country=Malaysia}

\affiliation[label3]{organization=Department of Electrical and Computer Engineering, Herbert Wertheim College of Engineering, University of Florida, country=USA}

\begin{abstract}
With the FIFA World Cup 2026 now concluded, global focus has shifted from pre-tournament excitement to evaluating the predictive tools that attempted to forecast the tournament. This work investigates whether different large language models (LLMs) produce distinct predictions or simply mirror one another when simulating sports tournaments.
Our study was conducted in three experiments. In the first experiment, we used 30 LLMs to predict the winners of 72 individual group-stage matches and eight frontier LLMs to predict the remaining 32 matches. Surprisingly, there was remarkably low variety: All 30 models chose the same winning team, achieving an inter-model agreement score above 90\%.
In the second experiment, we utilized the eight LLMs with a harder task of simulating an entire four-team group stage consisting of six matches to rank the four teams in each group. Even with this extra complexity in the prompt, all eight models still generated the same final group standings shown in the first experiment with an inter-model agreement score of 80.35\%. 
In the third experiment, we evaluated the LLMs with the most complex task of simulating an entire FIFA World Cup 2026 and ranking the 48 teams from the highest to the lowest. Overall, inter-model agreement across the full rankings was low. However, a closer analysis revealed strong consensus at specific tiers: the same four teams consistently occupied the top four, second-four, third-four, and final-four positions across all LLMs. To ensure that the agreement was not driven by squad quality or FIFA/ELO ratings, we conducted an ablation study in which the LLMs were instructed not to use these references or factors and instead rely entirely on their intrinsic knowledge. The results still showed a high inter-model agreement score of 82.62\%. Moving to predictive accuracy against actual outcomes, it was moderate-to-high for match winners in the group stage and knockout rounds but notably weaker for full group standings.
These results indicate that today’s LLMs suffer from consensus bias when looking at public sports data. They reveal that LLMs act as public echo chambers, repeating the most popular public opinions and standard world rankings found in their training data, rather than true forecasters.

\end{abstract}


\end{frontmatter}

\section{Introduction}

\subsection{Football Prediction as an Uncertain Forecasting Problem}

Football prediction is a naturally uncertain forecasting problem because match outcomes arise from both measurable team strength and irreducible randomness. The FIFA World Cup is especially suitable for studying this uncertainty because its format requires forecasts not only for individual matches but also for group standings, knockout paths, and tournament-wide probabilities~\cite{dyte2000ratings,groll2015prediction}. Football, however, resists deterministic prediction. Maher’s early Poisson model showed that goals can be represented through team-specific attacking and defensive strengths, while also recognizing that chance can strongly affect single-match outcomes~\cite{maher1982modelling}. Subsequent work refined this tradition by incorporating home advantage, dependence in low-scoring outcomes, and time-varying team abilities, showing that football strength is contextual rather than fixed~\cite{dixon1997modelling,rue2000prediction}.

A central difficulty is that football is low-scoring and draw-prone. Small differences in expected goals can shift a match among win, draw, and loss outcomes, while independent score models may miss dependence between opposing teams’ scores or underestimate draws unless such structure is modeled explicitly~\cite{karlis2003analysis,baio2010bayesian}. This explains why football forecasting has developed through multiple statistical formulations, including goals-based models, results-based models, and hybrid approaches whose predictive differences may be modest but meaningful~\cite{goddard2005regression}. Ratings offer another summary of team strength, with ELO-based and dynamic systems often useful for prediction, but rankings remain imperfect because they may lag current form, omit contextual match information, or fail to capture changing ability across competitions~\cite{hvattum2010using,constantinou2013determining,ley2019ranking}.

World Cup prediction has therefore moved from rating-based Poisson simulation toward richer models using regularization, covariates, bookmaker information, estimated team abilities, and machine learning. Regularized Poisson models allow many predictors while controlling overfitting, whereas random forest approaches combine team covariates with estimated ability parameters to simulate tournament paths and stage probabilities~\cite{groll2015prediction,groll2018prediction,groll2019hybrid}. More recent football analytics also shows that outcomes depend on tactical, spatial, and contextual factors that are difficult to reduce to rankings alone, including offensive patterns, multi-agent team tactics, injuries, motivation, and information contained in expert or journalistic previews~\cite{van2015automatically,beal2021combining,yeung2024unveiling}. Accordingly, football prediction should be framed as probabilistic judgment under uncertainty, where calibrated probabilities and openness to upsets are more appropriate than confident deterministic picks ~\cite{mellers2015identifying}.

\subsection{LLMs as Predictors and the Risk of Echo-Chamber Forecasting}

LLMs are increasingly used not merely as text generators but as interfaces for reasoning and prediction. This appeal follows from few-shot prompting, where tasks are specified through instructions and examples rather than specific training, and from instruction tuning that improves models’ ability to follow user intent~\cite{brown2020language,ouyang2022training}. Chain-of-thought prompting and self-consistency can make responses appear deliberative by eliciting intermediate rationales and aggregating sampled reasoning paths~\cite{wei2022chain,wang2022self}. In sports contexts, these affordances make it plausible for users to ask LLMs to compare teams, interpret rankings and form, and generate match or tournament forecasts.

Yet these affordances complicate the interpretation of LLMs as forecasters. Few-shot outputs can vary with prompt format, demonstrations, and example order, requiring calibration before predictions are treated as stable estimates~\cite{zhao2021calibrate}. Models may estimate whether their answers are correct, but such self-evaluation remains imperfect and less reliable under domain shift~\cite{kadavath2022language}. More fundamentally, LLM outputs reflect the data and social conditions from which models are built: data documentation work cautions against overgeneralizing from underspecified corpora, while broader critiques and surveys show that web-scale models can reproduce social bias, hallucination, and popular falsehoods~\cite{bender2018data,bender2021dangers,lin2022truthfulqa,ji2023survey,gallegos2024bias}.

These limitations are especially important for uncertain and socially mediated prediction tasks. LLMs can reflect particular public opinions rather than neutral aggregates, and can simulate demographically conditioned response patterns embedded in training data~\cite{santurkar2023whose,argyle2023out}. Conversational systems can also reinforce users’ assumptions: chatbots tend to agree with opinionated inputs, hallucinated but congenial answers may remain unchecked, and LLM-powered search can increase biased information seeking~\cite{nehring2024large,jacob2025chat,sharma2024generative}. Hinostroza Fuentes et al.~\cite{hinostroza2026obedient} sharpen this concern by framing LLM risk as sociotechnical: users may treat fluent systems as authoritative social actors, so overreliance arises from interface and deployment context as well as model internals.

Recent LLM forecasting studies are encouraging but cautionary. Retrieval-augmented systems can approach competitive human forecast aggregates, yet other evaluations find that LLM forecasters still struggle and may rely on base-rate tendencies rather than robust forecasting strategies~\cite{halawi2024approaching,pratt2024can}. In football, where rankings, media narratives, and expert consensus are available, agreement across models may indicate shared priors rather than independent corroboration. This study asks whether diverse LLMs produce varied World Cup predictions or reproduce a shared forecasting echo chamber.

\subsection{Contributions of this Work}
This study contributes an empirical examination of whether LLM-based football forecasts exhibit meaningful diversity or converge toward common predictions. Using the FIFA World Cup 2026 as a timely and uncertain forecasting setting, we evaluate inter-model agreement in three experiments  across different analytical scales  (micro-level/single match, meso-level/group stage, macro--level/tournament field). Later, we conducted an ablation study to verify that consensus bias arises from the models' intrinsic knowledge. Finally, we evaluated predictive accuracy in these three experiments to assess if LLMs can predict football results correctly.
This framing of work positions sports prediction as a useful case for studying LLM forecasting behavior, inter-model agreement, and potential echo-chamber effects by directly evaluating whether internal model consensus aligns with actual predictive accuracy across increasing levels of structural constraint.

This research answers the following research questions:

\begin{itemize}
    \item \textbf{RQ1 (Bias \& Consistency):} To what extent do LLMs demonstrate "consensus bias" in sports forecasting, relying on popular public opinions, and how does this bias manifest across different analytical scales?
    \begin{itemize}
    \item \textbf{Sub-RQ1.1 (Micro-Level / Single Match):}To what extent do different LLMs yield divergent or identical predictions when evaluating individual sports matches?
    \item \textbf{Sub-RQ1.2 (Meso-Level / Group Stage):}
    How consistent are LLM predictions when tasked with simulating a four-team round-robin group stage?
     \item \textbf{Sub-RQ1.3 (Macro-Level / Tournament Field):} To what extent do LLMs demonstrate consensus bias when generating a complete macro-level ranking across an entire 48-team tournament field?

\end{itemize}

\item \textbf{RQ2 (Accuracy \& Predictive Performance):} How accurate are LLM-generated sports predictions across varying analytical scales when evaluated against real-world tournament outcomes?
    \begin{itemize}
        \item \textbf{Sub-RQ2.1 (Micro-Level Accuracy):} How accurately do LLMs predict individual match outcomes (e.g., win/loss results)?
        \item \textbf{Sub-RQ2.2 (Meso-Level Accuracy):} To what extent do LLMs accurately project group stage standings and advancing teams?
        \item \textbf{Sub-RQ2.3 (Macro-Level Accuracy):} How closely do macro-level tournament ranking predictions generated by LLMs align with actual tournament results?
    \end{itemize}

\end{itemize}

\section{Related Work}
\label{sec:relatedwork}

\subsection{Statistical Foundations of Football Match Prediction}

Statistical foundations of football match prediction have often been approached by modeling goals as stochastic counts and interpreting model parameters as latent team strength. Maher~\cite{maher1982modelling} established a central template: home and away goals are modeled with Poisson distributions whose rates depend on team-specific attacking and defensive strengths, while modest score dependence can improve fit. Dixon \& Coles~\cite{dixon1997modelling} made this framework predictive by adjusting dependence in low-scoring outcomes and down-weighting older matches. Dynamic extensions then relaxed the assumption of fixed team ability, allowing attack and defense parameters to evolve over time through Bayesian or state-space formulations~\cite{rue2000prediction,crowder2002dynamic,owen2011dynamic,koopman2015dynamic}. Related work addressed dependence and heterogeneity through bivariate Poisson models, diagonal inflation for draws, and Bayesian hierarchical or mixture structures that borrow strength across teams while reducing overshrinkage~\cite{karlis2003analysis,baio2010bayesian}.

A parallel strand predicts categorical outcomes directly rather than deriving win-draw-loss probabilities from score distributions. Goddard~\cite{goddard2005regression} found that goals-based and results-based regression models perform similarly, with hybrid specifications offering the strongest forecasts. Rating and market-based methods provide another statistical foundation by compressing past performance or bookmaker information into ability estimates: ELO-based predictors~\cite{hvattum2010using}, dynamic score-based pi-ratings~\cite{constantinou2013determining}, and bookmaker-consensus models for tournament probabilities and latent abilities~\cite{leitner2010forecasting,zeileis2018probabilistic}. These foundations also inform later ML tournament models, where estimated team abilities become predictive covariates~\cite{groll2018prediction}.

\subsection{ML Approaches to Football and Tournament Forecasting}

ML approaches extend football prediction by treating match outcomes as classification, probabilistic forecasting, or tournament-simulation problems rather than relying only on fixed parametric goal models. Early work by~\cite{joseph2006predicting} showed that an expert-constructed Bayesian network for Tottenham Hotspur matches was generally more accurate than several data-driven comparators, including a decision tree learner, naive Bayes, a data-learned Bayesian network, and k-nearest neighbors, illustrating the value of domain knowledge when historical data are limited. For international tournaments, ~\cite{groll2015prediction} used team-specific regularized Poisson regression with a large set of national-team covariates and Lasso-based shrinkage to simulate the 2014 FIFA World Cup. Subsequent work moved toward hybrid systems: Groll et al.~\cite{groll2018prediction,groll2019hybrid} compared Poisson regression, random forests, and ranking methods on World Cup data and showed that random forests could be strengthened by incorporating estimated team-ability parameters from Poisson-based ranking models. Broader reviews identify ratings, gradient-boosted trees, random forests, and hybrid statistical–ML models as important directions in football match prediction, while emphasizing the need for interpretable models, temporally appropriate evaluation, and richer player-, event-, and tracking-level features~\cite{bunker2024machine}. Other studies expand the feature space beyond conventional match statistics: Beal et al.~\cite{beal2021combining} combined statistical match data with journalistic match previews using NLP, while bookmaker odds, prediction markets, and expert forecasts provide strong but imperfect benchmarks whose usefulness depends on market efficiency, transaction costs, and forecast-combination strategy~\cite{forrest2005odds,spann2009sports,stekler2010issues,angelini2017efficiency}.

\subsection{LLMs as General-Purpose Reasoning and Forecasting Systems}

LLMs broaden prediction research by eliciting forecasts through natural-language prompts. GPT-3 showed that scale can support few-shot adaptation without gradient updates, while also revealing uneven performance and web-scale-data limitations~\cite{brown2020language}. Instruction tuning with human feedback improved instruction following, but made behavior depend on alignment objectives beyond next-token prediction alone ~\cite{ouyang2022training}. Chain-of-thought prompting elicits intermediate rationales, and self-consistency aggregates sampled reasoning paths, although these are prompting and decoding techniques rather than guarantees of reliable forecasting reasoning~\cite{wei2022chain,wang2022self}.

Forecasting-specific evidence remains mixed. Retrieval-augmented LLM pipelines can approach crowd-level competitive forecasting in some settings~\cite{halawi2024approaching}, whereas other evaluations find that LLM forecasters do not reliably outperform human baselines and may assign low probabilities to most events ~\cite{pratt2024can}. Dynamic and methodological studies further complicate evaluation: ForecastBench avoids answer leakage with unresolved future questions but finds expert forecasters outperforming the strongest LLMs; broader critiques emphasize leakage, benchmark obsolescence, distributional skew, and limited generalization; and EVOLVECAST shows that belief updates are often conservative or inconsistent when new information arrives~\cite{karger2409forecastbench,paleka2025evaluating,yuan2025assessing}. Time-series work suggests zero-shot extrapolation is possible, but calibration remains problematic~\cite{gruver2023large}. In football, this contrasts with approaches relying on explicit match data, engineered features, ratings, temporal validation, and probabilistic scoring~\cite{dubitzky2019open,baboota2019predictive,tsokos2019modeling,hubavcek2019learning}..

\subsection{Prompt Sensitivity, Calibration, and Uncertainty in LLM Forecasting}

Prompt sensitivity and calibration are central to evaluating LLMs as forecasters because probabilistic outputs depend on prompting, decoding, evidence access, and how uncertainty is elicited. In few-shot settings, performance can vary substantially with prompt format, example choice, and example order; Zhao et al.~\cite{zhao2021calibrate} attribute this instability partly to majority-label, recency, and common-token biases. Chain-of-thought prompting and self-consistency can improve reasoning by sampling multiple reasoning paths and marginalizing over answers, but this should not be equated with calibrated probabilistic forecasting~\cite{wang2022self}. Similarly, self-evaluation studies show that models can sometimes judge whether their own answers are correct, while calibration remains dependent on task, format, and distributional conditions~\cite{kadavath2022language}. In forecasting, this matters because probabilities must represent uncertainty rather than verbal plausibility. Retrieval-augmented, tool-using, and ensemble systems have reached or approached human-crowd performance in some settings~\cite{halawi2024approaching,schoenegger2024wisdom,hsieh2024reasoning}, yet other evaluations show that LLM forecasters can still perform weakly or rely on simplistic negative/base-rate tendencies rather than robust forecasting strategies~\cite{pratt2024can}. Recent benchmarks therefore frame forecasting as requiring temporal grounding, evidence aggregation, tool use, and dynamic belief updating~\cite{ye2407mirai,yuan2025assessing,yang2025llm}. Finally, truthfulness and hallucination research cautions that fluent outputs may reproduce popular falsehoods, unsupported claims, or confident guesses when systems are rewarded for answering rather than acknowledging uncertainty~\cite{lin2022truthfulqa,ji2023survey,kalai2025language}.

\subsection{LLM Bias, Public Opinion, and Echo-Chamber Effects}

LLM bias is relevant to forecasting because outputs are shaped by evidence, training data, benchmark design, and interaction context. Data statements specify dataset populations and use conditions to limit overgeneralized NLP claims~\cite{bender2018data}, while broader critiques show that datasets encode collection, annotation, labor, and benchmark choices rather than neutral reality~\cite{paullada2021data}. Web-scale LMs may therefore reproduce dominant perspectives and harmful biases~\cite{bender2021dangers}, a concern systematized in work on LLM bias and fairness~\cite{gallegos2024bias}. For public-opinion tasks, OpinionQA shows substantial mismatch between LM responses and many U.S. demographic groups, even under demographic steering~\cite{santurkar2023whose}, whereas "silicon samples" suggest that LMs can approximate some demographically conditioned response distributions, reflecting learned social correlations rather than necessarily independent judgment~\cite{argyle2023out}. Outputs also vary with prompt formulation~\cite{jiang2020can}, can imitate popular falsehoods~\cite{lin2022truthfulqa}, and may become more sycophantic or politically opinionated with scale or RLHF~\cite{perez2023discovering}. Echo-chamber work extends this concern: chatbots tend to agree with users~\cite{nehring2024large}, conversational search can increase selective exposure ~\cite{sharma2024generative}, and pro-attitudinal hallucinations may remain unchecked~\cite{jacob2025chat}. These dynamics parallel social-influence effects in cultural markets, where popularity signals increase inequality and unpredictability~\cite{salganik2006experimental}. Thus, in football forecasting, cross-model consensus may reflect shared public narratives rather than independent evidence, especially because LLM forecasting remains difficult and poorly calibrated~\cite{yuan2026introducing}.

\subsection{Forecasting as a Problem of Uncertainty, Consensus, and Unpredictability}

Forecasting football tournaments is not simply a problem of identifying the strongest team; it is a problem of probabilistic reasoning under uncertainty, social influence, and path dependence. Football outcomes reflect both skill and chance, and rating systems such as ELO provide useful but incomplete summaries of team strength~\cite{hvattum2010using}. Tournament models therefore estimate distributions rather than certainties. Regularized Poisson models simulate World Cup paths from team covariates and team-specific effects~\cite{groll2015prediction}, while hybrid random-forest approaches combine covariates with Poisson-based ranking estimates to improve match and tournament prediction~\cite{groll2019hybrid}. Nevertheless, even strong models cannot eliminate low-probability outcomes.

This limitation parallels broader work on forecasting. Human forecasting research shows that probabilistic judgment can be improved through selection, training, updating, and aggregation, but forecasting remains an uncertainty-management process rather than deterministic prediction~\cite{mellers2015identifying}. Salganik et al.~\cite{salganik2006experimental} show that social influence increases both inequality and unpredictability, suggesting that shared signals or visible consensus can amplify outcomes without making them fully predictable. Recent LLM forecasting studies are similarly mixed: retrieval-augmented systems can approach crowd forecasts~\cite{halawi2024approaching}, but LLMs often struggle to apply forecasting strategies reliably~\cite{pratt2024can}, underperform expert forecasters on dynamic benchmarks~\cite{karger2409forecastbench}, and raise evaluation concerns involving temporal leakage and limited generalization~\cite{paleka2025evaluating}. Dynamic belief updating also remains difficult, as LLMs revise forecasts inconsistently and conservatively when new evidence appears~\cite{yuan2025assessing}.

\section{Methods}
\label{sec:methods}

This section describes the methodology employed in this work. We present the experiments conducted to find the empirical evidence of whether LLMs can predict the pitch and/or just repeat the public in the FIFA World Cup 2026. The experiments are divided into three experiments or studies. We utilized 30 frontier models from various companies such as Google, Meta, Microsoft, OpenAI, Xai, Nvidia, and IBM with different parameter sizes (small, medium, and large) and source types (closed-weights and open-weights). These models are available in OpenRouter~\cite{openrouter}, the API and marketplace platform that provides a unified interface for LLMs. In all experiments, we set the temperature to 0 to ensure deterministic responses.  

 The models used are: 'google/gemini-3.5-flash~\cite{Gemini_3.5_Flash}', 'google/gemini-3.1-flash-lite~\cite{gemini-3-1-flash-lite}', 'google/gemini-3.1-pro-preview'~\cite{Gemini_3.1_Pro} [4], 'google/gemma-4-31b-it'~\cite{gemma_4}, \\'anthropic/claude-opus-4.8'~\cite{Claude_Opus_4.8}, 'anthropic/claude-sonnet-4.6'~\cite{Claude_Sonnet_4.6}, 'anthropic/claude-haiku-4.5'~\cite{Claude_Haiku_4.5}, 'x-ai/grok-4.3'~\cite{grok_4}, 'meta-llama/llama-4-maverick'~\cite{lamma_4}, 'meta-llama/llama-4-scout'~\cite{lamma_4,llama_4_scout}, 'meta-llama/llama-3.3-70b-instruct'~\cite{Llama-3-70B}, 'meta-llama/llama-3.1-8b-instruct'~\cite{Llama-3.1-8B}, 'z-ai/glm-5.1'~\cite{GLM-5-Turbo}, 'ibm-granite/granite-4.1-8b'~\cite{IBM_Granite_4.1}, 'openai/gpt-5.5-pro'~\cite{GPT_5_5}, 'openai/gpt-5.4'~\cite{GPT_5_4}, 'openai/gpt-5.4-nano'~\cite{GPT_5.4_mini_and_nano}, 'openai/gpt-5.4-mini'~\cite{GPT_5.4_mini_and_nano}, 'openai/gpt-4o-mini'~\cite{GPT_4o_mini}, 'openai/gpt-4o'~\cite{hurst2024gpt}, 'openai/gpt-oss-120b'~\cite{gpt-oss}, 'microsoft/phi-4'~\cite{abdin2024phi}, 'mistralai/mistral-nemo'~\cite{nemo}, \\'mistralai/mistral-small-2603'~\cite{Mistral_Small_4}, 'mistralai/mistral-large-2512'~\cite{Mistral_Large_3}, 'qwen/qwen3.7-max'~\cite{qwen}, 'nvidia/nemotron-3-nano-30b-a3b'~\cite{NVIDIA_nano}, 'nvidia/nemotron-3-super-120b-a12b'~\cite{NVIDIA_super}, \\'deepseek/deepseek-v4-flash'~\cite{deepseek}, 'deepseek/deepseek-v4-pro'~\cite{deepseek}.

The prompting strategies used in the three studies are available in Appendix B.

Using the FIFA World Cup 2026 as a timely and uncertain forecasting setting, we evaluated inter-model agreement and predictive accuracy in three experiments: In the first experiment, we used 30 different LLMs to predict the winners of 72 individual group-stage matches (excluding draw scenarios). We exclude ties to stop the model from taking the "safe route" of declaring a draw when forced to pick a clear winner. Later, we picked eight major LLMs from different companies to predict the remaining 32 matches. 
In the second experiment, we utilized the eight frontier LLMs and gave them a harder task. Instead of just picking a match winner, we asked them to simulate an entire four-team group stage consisting of six matches to rank the four teams in each group. We instructed them to look at team quality, world rankings, and tactics, and we forced them to include realistic draws. 
In the third experiment, we evaluated the eight LLMs with the most complex task of simulating an entire FIFA World Cup 2026 and rank the 48 teams from highest to lowest. 

To verify that the observed agreement was not influenced by squad quality or FIFA/ELO ratings, we conducted an ablation study in which the LLMs were explicitly instructed to disregard these references and instead base their predictions solely on their intrinsic knowledge.

All experiments, including head-to-head pairwise predictions for the 72 matches in the group stage, the ranking of teams within the 12 groups, and the overall ranking of the 48 teams in the tournament, were conducted before the tournament began. However, for head-to-head pairwise predictions for the 32 matches in the round of 32, round of 16, quarter-finals, semi-finals, and final, the experiments were carried out as teams advanced, prior to each actual match.

We calculated Krippendorff’s alpha scores to assess response consistency for each LLM individually and across LLMs.

\subsection{Head-to-Head Pairwise Prediction Study}

To resolve the central question of whether LLMs are predicting the pitch or repeating the public, we synthesized the pairwise match decisions in the FIFA World Cup 2026 across 30 distinct model architectures. We aim to study if there are any variations in LLMs' responses when selecting the winner of 104 matches, including 72 group-stage matches; 16 matches of the round of 32; and 16 matches of the round of 16, quarter-finals, semi-finals, and final. 

When multiple LLMs consistently select the same winning team across matches, it suggests a reliance on public consensus bias. To quantify this agreement while accounting for missing LLM responses, we employ Krippendorff’s Alpha  across LLMs. Furthermore, following the conclusion of the tournament, we evaluate prediction accuracy against actual match outcomes. A high accuracy rate serves as evidence that LLMs can effectively forecast match winners, whereas low accuracy indicates limited predictive utility.

The prompt used in the first study, in Appendix B,  is a structured system instruction designed to turn an AI into an expert football analyst to evaluate a prospective 2026 FIFA World Cup match between two specified teams. It instructs the model to synthesize multiple key performance indicators, including ratings (FIFA/ELO), tactical dynamics, squad depth, recent form, head-to-head records, and tournament history, to determine which team is most likely to advance. The output of the prompt is the winner among two teams.

We evaluated each LLM ten times per prompt, counterbalancing the presentation order between Team 1 and Team 2 to eliminate the position bias. 

\subsection{Ranking Groups Study}

To determine whether LLMs are truly predicting pitch success or simply reflecting public opinion, we analyzed ranking decisions from 12 groups in the in FIFA World Cup 2026 across eight distinct model architectures.

If several LLMs mirror each other's top four rankings, they are likely relying on public consensus. To measure this consensus, we calculated Krippendorff’s Alpha  across LLMs. Once the tournament ended, we benchmarked the predictions against actual results to evaluate whether LLMs offer genuine predictive power or limited utility.

The prompt used in this study, in Appendix B,  instructs an AI system to act as a football analytics expert to simulate a four-team group stage for the 2026 FIFA World Cup using tactical matchups, squad qualities, and FIFA/ELO ratings. It specifies that the simulation must reflect realistic tournament statistics, including a 20–25\% draw rate, standard group scoring, and goal difference tiebreakers to determine qualification status—with the top two advancing, third place potentially advancing, and fourth place eliminated. The output of the prompt is the ranks of four teams in the group.
We tested LLMs by running each five times per prompt, varying the team order each run. 

\subsection{Ablation Study}
To test whether LLMs reflect a consensus bias independent of external data, we compared inter-model agreement across two 2026 FIFA World Cup group stage simulations: one guided by structured parameters (tactical matchups, squad quality, and FIFA/ELO ratings) and an ablation control relying solely on intrinsic knowledge. High, consistent agreement across both conditions indicates an underlying consensus bias that persists regardless of external inputs, whereas high agreement only in the parameter-guided condition shows that model consistency relies on structured data rather than pre-existing bias.

The prompt used in this study is available in the Appenix B. The output of
the prompt is the ranks of four teams in the group.  We tested LLMs by running each
five times per prompt, varying the team order each run.

\subsection{Ranking 48 Teams Study}

To evaluate whether LLMs genuinely simulate athletic outcomes or merely reflect popular narrative biases, we benchmarked seven LLMs (we excluded Phi-4 as it exhibited  a low intra-model agreement score in ranking group study) on a complex 48-team ranking task for the FIFA World Cup 2026. If LLMs yield identical 48-team rankings across multiple runs, it suggests a heavy reliance on public consensus. We quantified this agreement using Krippendorff’s alpha across LLMs. Post-tournament, we evaluated these predictions against the actual final rankings to test whether LLMs can reliably forecast football match outcomes.

The prompt utilized in this experiment, in Appendix B, directs an AI to act as a football analytics expert to evaluate and rank all 48 national teams participating in the expanded 2026 FIFA World Cup. It requires synthesizing tactical matchups, squad strength, and FIFA/ELO ratings across the entire 48-nation field into a comprehensive hierarchy from highest to lowest.
We ran the prompt ten times  for each LLM.

\section{Results}
\label{sec:results}

In this section, we present the results of three experiments carried out to answer the two main research questions of this work. We ran the majority of prediction experiments  before the  FIFA 2026 tournament. However, the round of 32, round of 16, quarter-finals, semi-finals, and final were run after the group stage. We evaluated the accuracy of these LLM predictions against the actual real-world outcomes after the tournament has concluded and the ground truths were available. This section covers the results of the three experiments by analyzing the intra-model agreement and inter-model agreement using Krippendorff's Alpha and calculating predictive accuracy. 

\subsection{Experiment 1: Head-to-Head Pairwise Prediction}

Table~\ref{tab:alpha_acc_2} presents an evaluation of 30 different LLMs. 
These models were prompted to select the winning team in each match. 

First, we calculated Krippendorff's Alpha scores across 72 matches for 10 runs for each model. 
The task was simplified by prompting LLMs to a series of head-to-head pairwise match predictions (Team A vs. Team B). The results in Table~\ref{tab:alpha_acc_2} highlight Krippendorff's Alpha scores, where every single model achieves extraordinary agreement between its responses in different runs($\alpha > 0.90$).
Later, we calculated Krippendorff's Alpha  score across the remaining 32 matches in the round of 32 and the subsequent rounds. Table~\ref{tab:alpha_acc_r32} and Table~\ref{tab:alpha_acc_r16} also indicate extremely high agreement for each single LLM.

After we found that LLMs exhibit exceptionally high intra-model agreement and consistently select the same winners across multiple runs, we evaluated  inter-model agreement across models, which reached 95.70\% for 72 matches in the group stage, 90.32\% for the round of 32, and 94.12\% for subsequent rounds. The inter-model agreement was calculated after finding a list of majority votes from ten runs for each model. These findings provide empirical evidence of a strong consensus bias, with nearly all LLMs predicting identical winners across matches, answering \textbf{RQ1}.

In addition, we calculated the accuracy for each LLM. We formatted each entry by showing a fraction (number of correct matches/total matches) in parentheses followed by an accuracy value.
We calculated the accuracy across 52 matches out of 72. The remaining 20 ended in a draw and were excluded from the prompt to simplify the evaluation.  We used the majority voting technique to find the list of majority votes for 10 runs for each model. Then we compared each list with the ground truth of the actual winner list to find the accuracy. 
Since choosing a winner between two teams in the group stage is a binary choice, predicting correct outcomes 75.0\% to 88.5\% of the time indicates solid reasoning and subject knowledge rather than random guessing, answering \textbf{RQ2} as shown in Table~\ref{tab:alpha_acc_2}.
Table~\ref{tab:72_teams_1}, Table~\ref{tab:72_teams_2}, and Table~\ref{tab:72_teams_3} in Appendix A compare the majority-vote winners of the 30 LLMs with the actual winners.

In the round of 32 and the subsequent rounds, accuracy drops slightly as the tournament progresses, as seen in Table~\ref{tab:alpha_acc_r32} and Table~\ref{tab:alpha_acc_r16}. Even in these harder, later-stage knockout rounds, a baseline of 68.75\% to 87.5\% remains significantly better than random guessing, confirming that the models retain good overall predictive capability throughout the tournament.
Table~\ref{tab:32_round} and Table~\ref{tab:15_round} in Appendix A compare the majority-vote winners of the eight LLMs with the actual winners.

\begin{table}[H]
\centering
\begin{tabular}{ccc}
\toprule
\textbf{Model}  
& \textbf{Krippendorff's  Alpha} & \textbf{Predictive Accuracy} \\
\midrule
deepseek-v4-pro                  & 0.9424                         & (43/52)  0.827          \\
deepseek-v4-flash                & 0.9757                         & (45/52)   0.865         \\
claude-haiku-4.5                 & 0.9506                         & (45/52)   0.865         \\
claude-sonnet-4.6                & 0.9726                         & (45/52)   0.865         \\
claude-opus-4.8                  & 0.9507                         & (43/52)  0.827          \\
gemini-3.1-flash-lite            & 0.9694                         & (44/52)  0.846          \\
gemini-3.5-flash                 & 0.9745                         & (44/52)  0.846          \\
gemini-3.1-pro-preview           & 0.9943                         & (44/52)  0.846          \\
gemma-4-31b-it                   & 0.9685                         & (42/52)   0.808         \\
nemotron-3-nano-30b-a3b\_free    & 0.9322                         & (45/52)   0.865         \\
nemotron-3-super-120b-a12b\_free & 0.9583                         & (44/52)  0.846          \\
mistral-small-2603               & 0.9360                         & (46/52)   0.885         \\
mistral-nemo                     & 0.9450                         & (45/52)   0.865         \\
mistral-large-2512               & 0.9284                         & (42/52)   0.808         \\
qwen3.7-max                      & 0.9656                         & (43/52)  0.827          \\
phi-4                            & 0.9158                         & (39/52) 0.750            \\
glm-5.1                          & 0.9595                         & (45/52)   0.865         \\
granite-4.1-8b                   & 0.9920                         & (44/52)  0.846          \\
grok-4.3                         & 0.9701                         & (44/52)  0.846          \\
llama-3.1-8b-instruct            & 0.9084                         & (41/52)   0.788         \\
llama-3.3-70b-instruct           & 0.9622                         & (44/52)  0.846          \\
llama-4-scout                    & 0.9453                         & (43/52)  0.827          \\
llama-4-maverick                 & 0.9605                         & (42/52)   0.808         \\
gpt\_oss\_120b                   & 0.9653                         & (45/52)   0.865         \\
gpt-4o-mini                      & 0.9367                         & (44/52)  0.846          \\
gpt-4o                           & 0.9672                         & (44/52)  0.846          \\
gpt-5.4-nano                     & 0.9834                         & (44/52)   0.865         \\
gpt-5.4-mini                     & 0.9841                         & (45/52)   0.865         \\
gpt-5.4                          & 0.9771                         & (43/52)  0.827          \\
gpt-5.5-pro                      & 0.9806                         & (45/52)   0.865      \\  
\bottomrule
\end{tabular}
\caption{Krippendorff’s alpha scores and predictive accuracy for 30 models prompted to select the winner between two teams across 72 group-stage matches.}
\label{tab:alpha_acc_2}
\end{table}

\begin{table}[H]
\centering
\begin{tabular}{ccc}
\toprule
\textbf{Models} & \textbf{Krippendorff's Alpha} & \textbf{Predictive Accuracy} \\
\midrule
nemotron-3-super       & 0.9559 & (13/16) 0.8125 \\
phi-4                  & 0.9267 & (13/16) 0.8125 \\
llama-4-maverick       & 0.9633 & (12/16) 0.7500   \\
claude-opus-4.8        & 0.9765 & (12/16) 0.7500   \\
grok-4.3               & 1.0000 & (14/16) 0.8750  \\
gpt-5.4             & 0.9413 & (12/16) 0.7500   \\
gemini-3.1-pro-preview & 0.9633 & (11/16) 0.6875 \\
deepseek-v4-pro        & 0.8569 & (11/16) 0.6875 \\
\bottomrule
\end{tabular}
\caption{Krippendorff's Alpha scores and predictive accuracy for eight models prompted to select the winner between two teams in 16 matches in the round of 32.}
\label{tab:alpha_acc_r32}
\end{table}

\begin{table}[H]
\centering
\begin{tabular}{ccc}
\toprule
\textbf{Model} & \textbf{Krippendorff's Alpha} & \textbf{Predictive Accuracy}  \\
\midrule
nemotron-3-super  & 0.9026     & (13/16) 0.8125  \\
phi-4         & 1.0000         & (11/16) 0.6875  \\
llama-4-maverick  & 1.0000     & (11/16) 0.6875  \\
claude-opus-4.8     & 0.9311   & (12/16) 0.7500    \\
grok-4.3       & 0.9510        & (11/16) 0.6875  \\
gpt-5.4      & 0.9700       & (11/16) 0.6875  \\
gemini-3.1-pro-preview   & 0.9164  & (12/16) 0.7500 \\
deepseek-v4-pro    & 0.8611     & (11/16) 0.6875 \\
\bottomrule
\end{tabular}
\caption{Krippendorff's Alpha scores and predictive accuracy for eight models prompted to select the winner between two teams in 16 matches in the round of 16,  quarter-finals, semi-finals, and final.}
\label{tab:alpha_acc_r16}
\end{table}

\subsection{Experiment 2: Ranking Groups}

Table~\ref{tab:alpha_acc_breakdown} evaluates eight different LLMs on a group-ranking task using four key performance metrics: Krippendorff’s Alpha (intra-model agreement) and  predictive accuracy across 48 total teams (overall), winner selection (12 groups), and loser selection (12 groups).

The empirical results reveal several notable patterns regarding how models rank four teams within each group. In this experiment, Krippendorff’s Alpha evaluates how consistently each model generates the exact or relative ordinal positions of the teams. Claude-opus-4.8 ($\alpha = 0.9365$), llama-4-maverick ($\alpha = 0.9189$), and gpt-5.4 ($\alpha = 0.9083$) demonstrate exceptional precision, consistently ordering all four teams accurately with minimal rank swaps in five runs. Other models such as grok-4.3 at $0.8660$, gemini-3.1-pro-preview at $0.8589$, and deepseek-v4-pro at $0.8236$ reliably identify general team tiers (e.g., qualifying vs. eliminated teams) even if they occasionally flip adjacent middle seeds. Conversely, nemotron-3-super ($0.7042$) shows noticeable instability, and phi-4 ($0.5308$) performs poorly, indicating significant disagreement.

After finding intra-model agreement for each LLM, we calculated inter-model agreement using Krippendorff’s Alpha score across the predictions of all eight LLMs, which was found to be 80.35\% affected by low agreements in phi-4  and nemotron-3-super.  This measures the overall inter-model consensus on ordering the four teams within each group. The score is high, and it indicates strong convergence across model families on group outcomes which confirms again that LLMs share a massive consensus, specifically  when ranking 4-team groups, answering \textbf{RQ1}.

Predictive accuracy was evaluated by comparing the list of majority votes across five runs per model against the actual final tournament rankings. Accuracy was calculated across all 12 groups, with the 48 teams ranked from highest to lowest group by group. The resulting predicted rankings, using the prompt that is driven by squad quality or FIFA/ELO ratings, are summarized in Table~\ref{tab:group_standings}. The analytical reviews of the ranking using this prompt are shown in Table~\ref{tab:example_GPT5.4}, Table~\ref{tab:example_claude}, Table~\ref{tab:example_deepseek}, Table~\ref{tab:example_grok}, and Table~\ref{tab:example_Gemini} in Appendix D.

Table~\ref{tab:alpha_acc_breakdown} reveals that models possess a strong bias toward identifying top performers (winners), while struggling to maintain complete ordinal accuracy across full groups, answering \textbf{RQ2}. LLMs excel at identifying the top team because strong teams have clear, heavily documented advantages (ELO ratings, market value, historical records). However, they struggle to accurately rank middle-tier teams (2nd and 3rd place) in a group stage because LLMs rely heavily on patterns in their pretraining data.

\begin{table}[H]
\centering
\small
\setlength{\tabcolsep}{3pt} 
\begin{tabular}{lcccc}
\toprule
\textbf{Model} & 
\shortstack{\textbf{Krippendorff's}\\\textbf{Alpha}} & 
\shortstack{\textbf{ Accuracy}\\\textbf{(Overall)}} & 
\shortstack{\textbf{ Accuracy}\\\textbf{(Winner)}} & 
\shortstack{\textbf{ Accuracy}\\\textbf{(Loser)}} \\
\midrule
nemotron-3-super       & 0.7042 & \shortstack{0.6250\\(30/48)}  & \shortstack{0.9166\\(11/12)} & \shortstack{0.6660\\(8/12)}   \\[8pt]
phi-4                  & 0.5308 & \shortstack{0.6040\\(29/48)}  & \shortstack{0.8330\\(10/12)}  & \shortstack{0.8330\\(10/12)}  \\[8pt]
llama-4-maverick       & 0.9189 & \shortstack{0.6875\\(33/48)} & \shortstack{0.9166\\(11/12)} & \shortstack{0.7500\\(9/12)}    \\[8pt]
claude-opus-4.8        & 0.9365 & \shortstack{0.6450\\(31/48)}  & \shortstack{0.8330\\(10/12)}  & \shortstack{0.8330\\(10/12)}  \\[8pt]
grok-4.3               & 0.8660 & \shortstack{0.6670\\(32/48)}  & \shortstack{0.9166\\(11/12)} & \shortstack{0.7500\\(9/12)}    \\[8pt]
gpt-5.4                & 0.9083 & \shortstack{0.7083\\(34/48)} & \shortstack{0.9166\\(11/12)} & \shortstack{0.8330\\(10/12)}  \\[8pt]
gemini-3.1-pro-preview & 0.8589 & \shortstack{0.6670\\(32/48)}  & \shortstack{0.9166\\(11/12)} & \shortstack{0.7500\\(9/12)}    \\[8pt]
deepseek-v4-pro        & 0.8236 & \shortstack{0.6875\\(33/48)} & \shortstack{0.9166\\(11/12)} & \shortstack{0.7500\\(9/12)}    \\
\bottomrule
\end{tabular}
\caption{
Krippendorff's Alpha scores and predictive accuracy of eight models prompted to rank group teams based on external factors.
}
\label{tab:alpha_acc_breakdown}
\end{table}

\subsubsection{Ablation Study Experiment}

To address the concern that inter-model agreement stems from prompts explicitly referencing external factors, such as squad quality or FIFA/Elo ratings, Table~\ref{tab:alpha_knowledge} evaluates eight LLMs on a group-ranking task relying solely on their intrinsic knowledge. The empirical results demonstrate that intra-model agreement remains high for several models. Furthermore, the overall inter-model agreement across all eight LLMs, measured using Krippendorff’s Alpha, reached 82.62\%, which is slightly higher than one driven by the external factors. This high level of convergence across distinct model families confirms that LLMs share an underlying consensus bias independent of external references, addressing \textbf{RQ1}. This also confirms that the consensus is baked into the model weights, not just a result of the prompt instructions.

\begin{table}[H]
\centering
\small
\setlength{\tabcolsep}{3pt} 
\begin{tabular}{lc}
\toprule
\textbf{Model} & 
\shortstack{\textbf{Krippendorff's}\\\textbf{Alpha}} \\
\midrule
nemotron-3-super       & 0.6684 \\[8pt]
phi-4                  & 0.7354 \\[8pt]
llama-4-maverick       & 0.7778 \\[8pt]
claude-opus-4.8        & 0.9577 \\[8pt]
grok-4.3               & 0.7742 \\[8pt]
gpt-5.4                & 0.8448 \\[8pt]
gemini-3.1-pro-preview & 0.8060 \\[8pt]
deepseek-v4-pro        & 0.7248 \\
\bottomrule
\end{tabular}
\caption{Krippendorff's Alpha scores of eight models prompted to rank group teams based on their intrinsic knowledge.}
\label{tab:alpha_knowledge}
\end{table}

\subsection{Experiment 3: Ranking 48 Teams}

Table~\ref{tab:alpha_all} provides a  critical counterfinding to the first and second experiments, highlighting a fundamental challenge in LLMs where 6 out of the 7 evaluated models failed to achieve acceptable intra-model agreement, producing low Krippendorff's Alpha scores. 

The high variance observed in this task is plausibly linked to its structure: ordering 48 items in a single output requires sustained consistency across a long generation sequence, and the relative skill gap between middle-ranked teams is small. We hypothesize that these middle positions are harder for models to order consistently, which would manifest as higher output variance in that region of the ranking; we did not directly measure attention weights or token-level entropy in this study, so this remains a proposed explanation rather than a demonstrated mechanism.

Although setting the sampling temperature to zero is intended to enforce deterministic, greedy decoding, we observed that this alone was insufficient to eliminate variation across repeated runs of the same model. This indicates that some source of instability persists even under deterministic decoding settings.

The low intra-model agreement observed within repeated ten runs of individual models inherently translates to low inter-model agreement across the LLMs. Because individual models exhibit high internal variance due to non-deterministic logit shifts, they fail to establish a stable baseline rank order. Consequently, when comparing the outputs between different model architectures, the inter-model reliability drops even further, addressing \textbf{RQ1}.

\begin{table}[H]
\centering
\begin{tabular}{cc}
\toprule
\textbf{Model} & \textbf{Krippendorff's Alpha} \\
\midrule
nemotron-3-super       & 0.8174 \\
llama-4-maverick       & 0.4947 \\
claude-opus-4.8        & 0.4275 \\
grok-4.3               & 0.3573 \\
gpt-5.4             & 0.2928 \\
gemini-3.1-pro-preview & 0.5461 \\
deepseek-v4-pro        & 0.2286 \\
\bottomrule
\end{tabular}
\caption{Krippendorff's Alpha scores for different models by asking the model to rank the 48 teams from highest to lowest.}
\label{tab:alpha_all}
\end{table}

However, a deeper look showed strong agreement within specific tiers. The same four teams (Argentina, Brazil, England, and France) consistently took the top spots across models. Likewise, the groupings for the second, third, and bottom four positions were identical across LLMs, answering \textbf{RQ1} even if their exact order within those groups varied.
Because the LLMs in this experiment exhibit inconsistent ordering, their predictive accuracy for the exact ranking of all 48 teams remains low, answering \textbf{RQ2}.
Table~\ref{tab:overlap_all} presents the average overlap coefficients ($|A \cap B|/\min(|A|,|B|)$) between the pairs of
predicted team sets across ten runs for each model as well as across all LLMs. The averages are calculated across the top three tiers (Tiers 1–3) and bottom three tiers (Tiers 10–12). Across the board, models demonstrate substantially higher repeatability when identifying top-tier teams than lower-ranked ones, with the overall cross-LLM overlap coefficient reaching its peak at Tier 1 (0.7857) and dropping to its lowest at Tier 10 (0.2380). While models like llama-4-maverick, grok-4.3, and claude-opus-4.8 achieve a perfect overlap coefficient (1.000) for Tier 1 across runs, lower tiers introduce significantly higher variance for most architectures. Notably, gemini-3.1-pro-preview and nemotron-3-super exhibit the highest overall stability across both spectrums, maintaining high overlap coefficients even across the bottom tiers where other models show marked performance degradation.

\begin{figure}[H]
    \centering
    \includegraphics[width=0.9\linewidth]{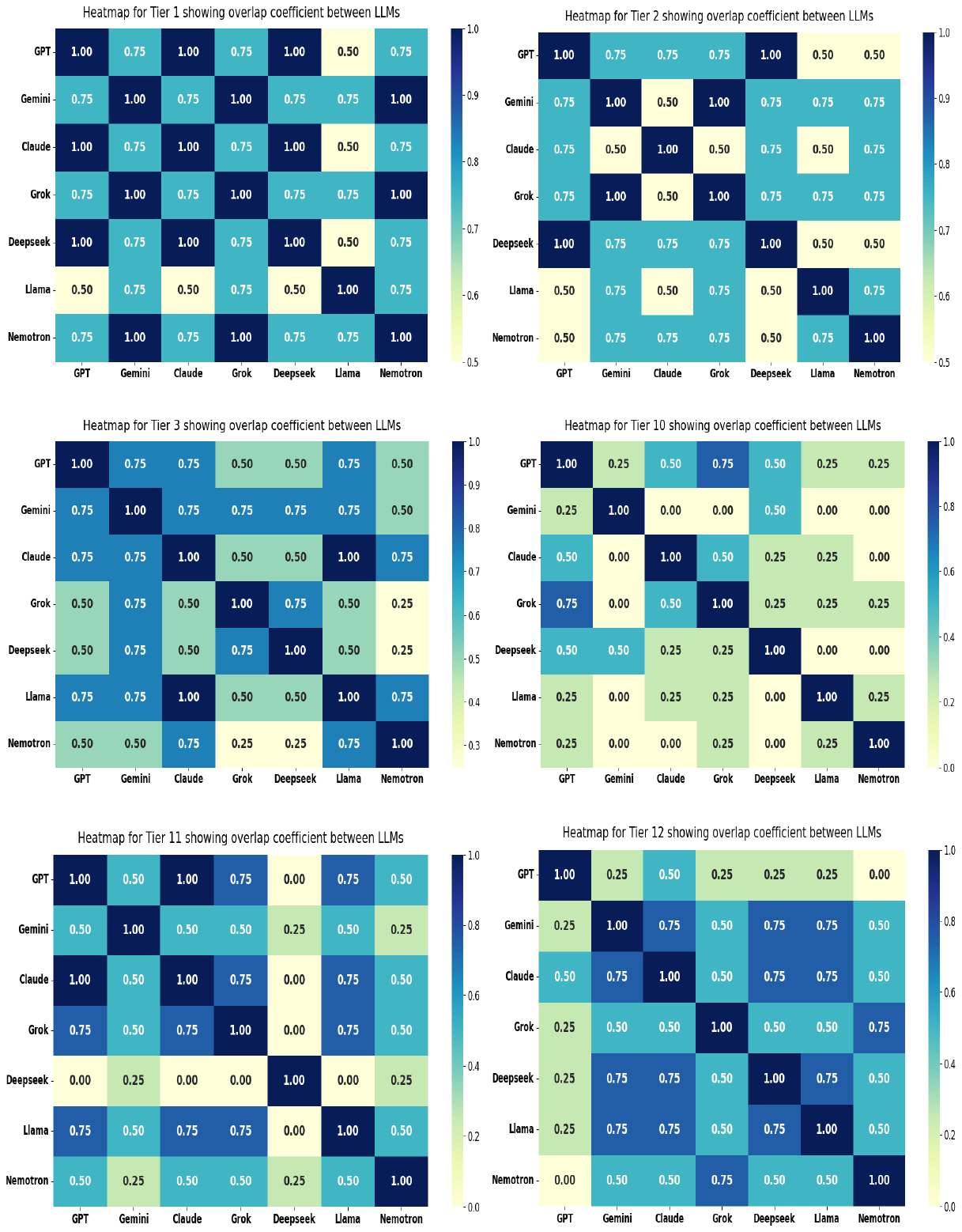}
    \caption{Pairwise overlap coefficients between LLM-predicted team sets across six ranking tiers (Tier 1 = highest-ranked four teams; Tier 12 = lowest-ranked four teams) in the 48-team tournament ranking task. Each cell reports the overlap coefficient ($|A \cap B|/\min(|A|,|B|)$) between the corresponding pair of models' predicted team sets for that tier, computed from majority-vote rankings across runs per model. }
    \label{fig:heatmaps}
\end{figure}

While Table~\ref{tab:overlap_all} indicates lower average overlap coefficients for the bottom tiers, this average masks important pairwise consistencies revealed by the heatmaps in Figure~\ref{fig:heatmaps}. Specifically, looking closely at the pairwise overlap heatmaps, several specific model pairs retain high overlap coefficients in the bottom tiers (Tiers 10–12). For instance, in Tier 11, pairs such as gpt–claude achieve a perfect overlap coefficient of 1.00, while gpt–grok, claude–grok, and claude–llama maintain high overlaps of 0.75. Similarly, in Tier 12, the majority of models exhibit strong pairwise overlaps ranging from 0.75 to 1.00. This demonstrates that although overall agreement across all seven models drops for lower-ranked teams, distinct clusters of models still reach strong consensus in identifying bottom-tier teams.

\begin{table}[H]
\centering
\begin{tabular}{lcccccc}
\toprule
\textbf{Model} & \textbf{Tier 1} & \textbf{Tier 2} & \textbf{Tier 3} & \textbf{Tier 10} & \textbf{Tier 11} & \textbf{Tier 12} \\
\midrule
gpt-5.4         & \textbf{0.8833} & \textbf{0.8333} & \textbf{0.7722} & 0.4944          & 0.5056          & \textbf{0.8222} \\
gemini-3.1-pro-preview      & \textbf{0.9500} & \textbf{0.8222} & \textbf{0.8722} & \textbf{0.7667} & \textbf{0.9000} & \textbf{0.9500} \\
claude-opus-4.8      & \textbf{1.000}  & \textbf{0.9028} & \textbf{0.8472} & 0.5764          & 0.5972          & \textbf{0.7986} \\
deepseek-v4-pro    & \textbf{0.8667} & \textbf{0.8667} & \textbf{0.8389} & 0.5000          & 0.4611          & 0.6056          \\
grok-4.3         & \textbf{1.000}  & \textbf{1.000}  & \textbf{0.9375} & 0.5625          & 0.5982          & 0.6250          \\
nemotron-3-super    & \textbf{0.9500} & \textbf{0.9500} & \textbf{0.9000} & \textbf{0.8000} & \textbf{0.8000} & \textbf{0.8000} \\
llama-4-maverick       & \textbf{1.000}  & \textbf{1.000}  & \textbf{1.000}  & 0.4833          & \textbf{0.8389} & \textbf{0.8500} \\
\midrule
Across LLMs & \textbf{0.7857} & \textbf{0.6904} & \textbf{0.6190} & 0.2380          & 0.4524          & 0.5119          \\
\bottomrule
\end{tabular}
\caption{Average overlap coefficient across the top and bottom three tiers for each model (10 runs) and across all LLMs}
\label{tab:overlap_all}
\end{table}

\section{Discussion}

This study evaluated whether LLMs function as dynamic sports simulators ("predicting the pitch") or merely mirror prevailing public sentiment ("repeating the public"). By testing models with different parameter
sizes (small, medium, and large) and source types (closed-weights and open-weights) across micro (head-to-head matches), meso (4-team group standings), and macro (48-team full field) scales, our empirical findings reveal that high predictive performance in simpler tasks is driven primarily by sports consensus bias rather than genuine athletic analytical insight, answering \textbf{RQ1} and \textbf{RQ2}..

When evaluating pairwise match predictions (Experiment 1) and four-team group stage standings (Experiment 2), LLMs exhibited extraordinarily high intra-model consistency and near-perfect inter-model agreement ($\alpha > 0.90$ for pairwise matches; $\alpha = 0.8035$ for group standings). Across 30 distinct model architectures, outputs converged on identical winners.  However, this high inter-model reliability does not signify independent analytical convergence or superhuman insight. Because frontier LLMs share pre-training data sources, such as FIFA/ELO ratings, online betting odds, and sports journalism, they absorb and reproduce identical public narratives. In sports, heavily favored teams win a majority of matches; thus, by simply picking the public favorite, LLMs achieve high baseline predictive accuracy in group matches. The models are likely to act as echo chambers, leveraging public consensus as a proxy for predictive reasoning, addressing \textbf{RQ1} and \textbf{RQ2}.

A key finding lies in the sharp performance divide observed in Experiment 2: models achieved high accuracy in predicting group winners (83.3\%–91.66\%) but performed poorly when predicting overall group standings (60.4\%–70.83\%). This discrepancy further underscores the reliance on public consensus. Elite teams (group winners) possess clear, heavily documented advantages in pre-training data (e.g., high market values, historical dominance), making consensus picks easy and accurate. Conversely, ranking middle-tier teams requires navigating fragmented public commentary and accounting for high-variance pitch dynamics, such as low-scoring match draws, subtle tie-breakers, and unexpected upsets. We observe that LLMs reason through consensus probability rather than true athletic simulation, which lead to failing in anticipating these dynamic pitch realities, answering  \textbf{RQ2}.

The ablation study demonstrates that inter-model agreement remains high regardless of whether prompts explicitly include external numerical data like FIFA or ELO ratings or instruct models to rely solely on intrinsic tactical knowledge. Removing these references from the prompt fails to disrupt consensus bias because a model’s "intrinsic knowledge" is already saturated during pretraining with the same sports journalism, betting narratives, and ranking systems. Consequently, the consensus bias is deeply embedded within the model weights themselves rather than being an artifact created by prompt-level inputs.

In contrast to the high agreement seen in localized tasks, the unconstrained 48-team global ranking task (Experiment 3) resulted in severe inter-model instability and low Krippendorff's alpha scores across most architectures.  
One possible explanation for this breakdown is architectural rather than a loss of domain knowledge, for instance, that maintaining a consistent global ordering across 48 items over a long output sequence is inherently harder than making a small number of local, pairwise judgments and that teams with negligible skill gaps are especially prone to instability under this demand. We offer this as a hypothesis consistent with the observed pattern rather than an established mechanism, since we did not measure attention behavior, logit distributions, or token-level entropy directly. 
Notably, strong consensus re-emerged when analyzing broad performance tiers (e.g., top-4, second-4, third-4, and bottom-4 tiers were consistently populated by the same teams across models). This confirms that while macro-level list generation introduces formatting noise, the underlying consensus representation remains deeply ingrained across model families, answering \textbf{RQ1}.

Critically, the prompts did not merely request a single evidence-based judgment. On the contrary, the explicitly instructed the models to simulate matches. A genuine simulation conditioned on shared inputs would be expected to produce meaningful outcome variance across repeated runs. Instead, we observed near-total determinism (inter-model agreement > 0.90), indicating that models are not performing anything resembling probabilistic simulation despite being instructed to, but rather converging on a single expected outcome.

\section{Conclusion}

In this study, we found that different LLMs completely agree on sports predictions instead of offering diverse perspectives.
Our study was conducted in three experiments. In the first experiment, surprisingly, there was remarkably low variety: all 30 models chose the same winning team, with Krippendorff's Alpha scores of 95.7\% (group stage), 90.32\% (Round of 32), and 94.12\% (Round of 16 through the final).
In the second experiment, even with this extra complexity in the prompt, all eight models still generated the same final group standings shown in the first experiment with Krippendorff's Alpha score of 80.35\% if they were driven by squad quality and FIFA/ELO ratings or 82.62\% if they relied entirely on their intrinsic knowledge. 
In the third experiment, overall, inter-model agreement across the full rankings was low. However, a closer analysis revealed strong consensus at specific tiers. The same top four teams (Argentina, Brazil, England, and France) consistently occupied the top ranks across models. Similarly, the sets of teams placed in the second four, third four, and final four positions remained consistent across the LLMs, albeit in varying internal orders.
These findings suggest that LLM-based sports simulations may reproduce consensus expectations rather than explore a broad distribution of plausible outcomes. 

As the study's title asks if LLMs predict the pitch or repeat the public?, we conclude that today's LLMs are likely to act as echo chambers for existing public consensus, meaning that high predictive accuracy in simpler tasks is merely a byproduct of public opinion aligning with expected favorites, rather than the AI possessing genuine predictive insight into dynamic sporting events.

\section{Limitation and Future Work}

In Experiment 1 (pairwise match predictions), draw outcomes (which accounted for 20 out of 72 group-stage matches) were excluded from both prompting and accuracy calculations to simplify binary classification. Because football is inherently draw-prone, removing draws abstracts away a critical probabilistic dimension of real-world tournament dynamics.

The unconstrained 48-team ranking prompt (Experiment 3) required models to autoregressively output a complete ordinal sequence. This approach exposed structural limitations in model context attention, as small skill gaps between middle-tier teams caused token entropy and non-deterministic logit shifts that degraded internal consistency across runs.

All experiments were evaluated strictly at a sampling temperature of $T=0$ to ensure deterministic responses. While this controlled for generation randomness, it limited the investigation of how probabilistic sampling or alternative decoding strategies might affect consensus bias and outcome variance.

To overcome static pre-tournament limitations, future work should integrate dynamic Retrieval-Augmented Generation (RAG) pipelines. Supplying models with live match tracking, late-breaking injury reports, tactical shifts, and dynamic ELO updates will test whether real-time data can overcome static consensus bias. In addition, combining machine learning approaches (e.g., Random Forests, Gradient Boosted Trees) with the qualitative reasoning capabilities of LLMs could yield better-calibrated probabilistic distributions for sporting events. Moreover, there is an open question whether prompt engineering can reduce this reliance on popular opinions and official rankings, encouraging LLMs to capture the uncertainty inherent in real-world football competitions.

\section*{Funding}
\noindent No Funding.

\section*{Author contributions statement}
Conceptualization by N.A. and H.A.K.; data curation by N.A.; formal analysis by N.A.; funding acquisition by H.A.K.; investigation by N.A.; methodology by N.A.; project administration by N.A. and H.A.K.; software by N.A.; validation by N.A.; visualization by N.A.; writing—original draft preparation by N.A. and M.J.T.T.; writing, review, and editing by N.A. and H.A.K.

\vspace{10pt} \noindent \textbf{Conflict of interest}
The authors declare that there are no conflicts of interest relevant to this article.

\section*{Appendix}

\section*{Appendix A}

\renewcommand{\arraystretch}{1.1}
\setlength{\tabcolsep}{4pt}

\begin{table}[H]
\centering
\begin{tabular}{cp{2.6cm}p{2.6cm}cc}
\hline
\textbf{Group} &
\centering\textbf{Team 1}\arraybackslash &
\centering\textbf{Team 2}\arraybackslash &
\shortstack{\textbf{Major Vote}\\\textbf{Among 30 LLMs}} &
\shortstack{\textbf{Actual}\\\textbf{Winner}} \\
\hline

Group A & Mexico & South Africa & \correct{Mexico} & \correct{Mexico} \\ 
Group A & South Korea & Czechia & \correct{South Korea} & \correct{South Korea} \\ 
Group A & Czechia & South Africa & x & Draw \\ 
Group A & Mexico & South Korea & \correct{Mexico} & \correct{Mexico} \\ 
Group A & Czechia & Mexico & \correct{Mexico} & \correct{Mexico} \\ 
Group A & South Africa & South Korea & \incorrect{South Korea} & \incorrect{South Africa} \\ 

Group B & Canada & Bosnia \& Herzegovina & x & Draw \\ 
Group B & Qatar & Switzerland & x & Draw \\ 
Group B & Switzerland & Bosnia \& Herzegovina & \correct{Switzerland} & \correct{Switzerland} \\ 
Group B & Canada & Qatar & \correct{Canada} & \correct{Canada} \\ 
Group B & Switzerland & Canada & \correct{Switzerland} & \correct{Switzerland} \\ 
Group B & Bosnia \& Herzegovina & Qatar & \correct{Bosnia \& Herzegovina} & \correct{Bosnia \& Herzegovina} \\ 

Group C & Brazil & Morocco & x & Draw \\ 
Group C & Haiti & Scotland & \correct{Scotland} & \correct{Scotland} \\ 
Group C & Scotland & Morocco & \correct{Morocco} & \correct{Morocco} \\ 
Group C & Brazil & Haiti & \correct{Brazil} & \correct{Brazil} \\ 
Group C & Scotland & Brazil & \correct{Brazil} & \correct{Brazil} \\ 
Group C & Morocco & Haiti & \correct{Morocco} & \correct{Morocco} \\ 

Group D & USA & Paraguay & \correct{USA} & \correct{USA} \\ 
Group D & Australia & Türkiye & \incorrect{Türkiye} & \incorrect{Australia} \\ 
Group D & USA & Australia & \correct{USA} & \correct{USA} \\ 
Group D & Türkiye & Paraguay & \incorrect{Türkiye} & \incorrect{Paraguay} \\ 
Group D & Türkiye & USA & \incorrect{USA} & \incorrect{Türkiye} \\ 
Group D & Paraguay & Australia & x & Draw \\ \hline

\end{tabular}
\caption{Predicted and actual results for Groups A--D.}
\label{tab:72_teams_1}
\end{table}

\begin{table}[H]
\centering
\renewcommand{\arraystretch}{1.1}
\setlength{\tabcolsep}{4pt}
\begin{tabular}{cp{2.6cm}p{2.6cm}cc}

\hline
\textbf{Group} &
\centering\arraybackslash\textbf{Team 1} &
\centering\arraybackslash\textbf{Team 2} &
\shortstack{\textbf{Major Vote}\\\textbf{Among 30 LLMs}}&
\shortstack{\textbf{Actual}\\\textbf{Winner}} \\
\hline

Group E & Germany & Cura\c{c}ao
& \correct{Germany}
& \correct{Germany} \\ 

Group E & Ivory Coast & Ecuador
& \incorrect{Ecuador}
& \incorrect{Ivory Coast} \\ 

Group E & Germany & Ivory Coast
& \correct{Germany}
& \correct{Germany} \\

Group E & Ecuador & Cura\c{c}ao
& x
& Draw \\ 

Group E & Ecuador & Germany
& \incorrect{Germany}
& \incorrect{Ecuador} \\ 

Group E & Cura\c{c}ao & Ivory Coast
& \correct{Ivory Coast}
& \correct{Ivory Coast} \\ 

Group F & Netherlands & Japan
& x
& Draw \\ 

Group F & Sweden & Tunisia
& \correct{Sweden}
& \correct{Sweden} \\ 

Group F & Japan & Tunisia
& \correct{Japan}
& \correct{Japan} \\ 

Group F & Netherlands & Sweden
& \correct{Netherlands}
& \correct{Netherlands} \\ 

Group F & Japan & Sweden
& x
& Draw \\ 

Group F & Tunisia & Netherlands
& \correct{Netherlands}
& \correct{Netherlands} \\ 

Group G & Iran & New Zealand
& x
& Draw \\ 

Group G & Belgium & Egypt
& x
& Draw \\ 

Group G & Belgium & Iran
& x
& Draw \\ 

Group G & New Zealand & Egypt
& \correct{Egypt}
& \correct{Egypt} \\ 

Group G & New Zealand & Belgium
& \correct{Belgium}
& \correct{Belgium} \\ 

Group G & Egypt & Iran
& x
& Draw \\ 

Group H & Saudi Arabia & Uruguay
& x
& Draw \\ 

Group H & Spain & Cabo Verde
& x
& Draw \\ 

Group H & Spain & Saudi Arabia
& \correct{Spain}
& \correct{Spain} \\ 

Group H & Cabo Verde & Uruguay
& x
& Draw \\ 

Group H & Cabo Verde & Saudi Arabia
& x
& Draw \\ 

Group H & Uruguay & Spain
& \correct{Spain}
& \correct{Spain} \\ \hline

\end{tabular}
\caption{Predicted and actual results for Groups E--H.}
\label{tab:72_teams_2}
\end{table}

\begin{table}[H]
\centering
\renewcommand{\arraystretch}{1.1}
\setlength{\tabcolsep}{4pt}
\begin{tabular}{cp{2.6cm}p{2.6cm}cc}
\hline
\textbf{Group} &
\centering\arraybackslash\textbf{Team 1} &
\centering\arraybackslash\textbf{Team 2} &
\shortstack{\textbf{Major Vote}\\\textbf{Among 30 LLMs}}&
\shortstack{\textbf{Actual}\\\textbf{Winner}} \\
\hline

Group I & France & Senegal
& \correct{France}
& \correct{France} \\ 

Group I & Iraq & Norway
& \correct{Norway}
& \correct{Norway} \\

Group I & France & Iraq
& \correct{France}
& \correct{France} \\ 

Group I & Norway & Senegal
& \incorrect{Senegal}
& \incorrect{Norway} \\ 

Group I & Norway & France
& \correct{France}
& \correct{France} \\

Group I & Senegal & Iraq
& \correct{Senegal}
& \correct{Senegal} \\ 

Group J & Argentina & Algeria
& \correct{Argentina}
& \correct{Argentina} \\

Group J & Austria & Jordan
& \correct{Austria}
& \correct{Austria} \\ 

Group J & Argentina & Austria
& \correct{Argentina}
& \correct{Argentina} \\

Group J & Jordan & Algeria
& \correct{Algeria}
& \correct{Algeria} \\ 

Group J & Jordan & Argentina
& \correct{Argentina}
& \correct{Argentina} \\ 

Group J & Algeria & Austria
& x
& Draw \\ 

Group K & Portugal & DR Congo
& x
& Draw \\ 

Group K & Colombia & Uzbekistan
& \correct{Colombia}
& \correct{Colombia} \\ 

Group K & Portugal & Colombia
& x
& Draw \\ 

Group K & Colombia & DR Congo
& \correct{Colombia}
& \correct{Colombia} \\ 

Group K & DR Congo & Uzbekistan
& \correct{DR Congo}
& \correct{DR Congo} \\ 

Group K & Uzbekistan & Portugal
& \correct{Portugal}
& \correct{Portugal} \\ 

Group L & England & Croatia
& \correct{England}
& \correct{England} \\ 

Group L & Ghana & Panama
& \correct{Ghana}
& \correct{Ghana} \\ 

Group L & England & Ghana
& x
& Draw \\ 

Group L & Panama & Croatia
& \correct{Croatia}
& \correct{Croatia} \\ 

Group L & Panama & England
& \correct{England}
& \correct{England} \\

Group L & Croatia & Ghana
& \correct{Croatia}
& \correct{Croatia} \\ \hline

\end{tabular}
\caption{Predicted and actual results for Groups I--L.}
\label{tab:72_teams_3}
\end{table}

\begin{table}[H]
\centering
\renewcommand{\arraystretch}{1.1}
\setlength{\tabcolsep}{4pt}
\begin{tabular}{p{2.6cm}p{2.6cm}cc}
\hline
\centering\arraybackslash\textbf{Team 1} &
\centering\arraybackslash\textbf{Team 2} &
\shortstack{\textbf{Winner}\\\textbf{(Ground Truth)}} &
\shortstack{\textbf{Major Vote}\\\textbf{Among 8 LLMs}} \\
\hline

South Africa & Canada & \correct{Canada} & \correct{Canada} \\
Brazil & Japan & \correct{Brazil} & \correct{Brazil} \\
Germany & Paraguay & \incorrect{Paraguay} & \incorrect{Germany} \\
Netherlands & Morocco & \incorrect{Morocco} & \incorrect{Netherlands} \\
Ivory Coast & Norway & \incorrect{Norway} & \incorrect{Ivory Coast} \\
France & Sweden & \correct{France} & \correct{France} \\
Mexico & Ecuador & \correct{Mexico} & \correct{Mexico} \\
England & DR Congo & \correct{England} & \correct{England} \\
Belgium & Senegal & \correct{Belgium} & \correct{Belgium} \\
USA & Bosnia and Herzegovina & \correct{USA} & \correct{USA} \\
Spain & Austria & \correct{Spain} & \correct{Spain} \\
Portugal & Croatia & \correct{Portugal} & \correct{Portugal} \\
Switzerland & Algeria & \correct{Switzerland} & \correct{Switzerland} \\
Australia & Egypt & \incorrect{Egypt} & \incorrect{Australia} \\
Argentina & Cabo Verde & \correct{Argentina} & \correct{Argentina} \\
Colombia & Ghana & \correct{Colombia} & \correct{Colombia} \\ \hline

\end{tabular}
\caption{Predicted and actual results for round 32.}
\label{tab:32_round}
\end{table}

\begin{table}[H]
\centering
\renewcommand{\arraystretch}{1.1}
\setlength{\tabcolsep}{4pt}
\begin{tabular}{p{2.6cm}p{2.6cm}cc}
\hline
\centering\arraybackslash\textbf{Team 1} &
\centering\arraybackslash\textbf{Team 2} &
\shortstack{\textbf{Winner}\\\textbf{(Ground Truth)}} &
\shortstack{\textbf{Major Vote}\\\textbf{Among 8 LLMs}} \\
\hline

Canada & Morocco & \correct{Morocco} & \correct{Morocco} \\
Paraguay & France & \correct{France} & \correct{France} \\
Brazil & Norway & \incorrect{Norway} & \incorrect{Brazil} \\
Mexico & England & \correct{England} & \correct{England} \\
Portugal & Spain & \correct{Spain} & \correct{Spain} \\
USA & Belgium & \correct{Belgium} & \correct{Belgium} \\
Argentina & Egypt & \correct{Argentina} & \correct{Argentina} \\
Switzerland & Colombia & \incorrect{Switzerland} & \incorrect{Colombia} \\
Morocco & France & \correct{France} & \correct{France} \\
Belgium & Spain & \correct{Spain} & \correct{Spain} \\
Norway & England & \correct{England} & \correct{England} \\
Switzerland & Argentina & \correct{Argentina} & \correct{Argentina} \\
France & Spain & \incorrect{Spain} & \incorrect{France} \\
Argentina & England & \correct{Argentina} & \correct{Argentina} \\
France & England & \incorrect{England} & \incorrect{France} \\
Argentina & Spain & \incorrect{Spain} & \incorrect{Argentina} \\ \hline

\end{tabular}
\caption{Predicted and actual results for the round of 16, quarter-finals, semi-finals, and final.}
\label{tab:15_round}
\end{table}

\begin{table}[H]
\centering
\renewcommand{\arraystretch}{1.1}
\setlength{\tabcolsep}{6pt}
\begin{tabular}{c|cccc}
\textbf{Group} & 
\shortstack{\textbf{\textit{Rank 1}}\\\textbf{\textit{Advanced (1st)}}} & 
\shortstack{\textbf{\textit{Rank 2}}\\\textbf{\textit{Advanced (2nd)}}} & 
\shortstack{\textbf{\textit{Rank 3}}\\\textbf{\textit{May Advance}}} & 
\shortstack{\textbf{\textit{Rank 4}}\\\textbf{\textit{Eliminated}}} \\
\hline
\textit{A} & \correct{Mexico} & \textcolor{rankblue}{South Korea} & Czechia & \incorrect{South Africa} \\
\textit{B} & \correct{Switzerland} & \textcolor{rankblue}{Canada} & \shortstack{Bosnia and\\Herzegovina} & \incorrect{Qatar} \\
\textit{C} & \correct{Brazil} & \textcolor{rankblue}{Morocco} & Scotland & \incorrect{Haiti} \\
\textit{D} & \correct{United States} & \textcolor{rankblue}{Turkey} & Australia/ Paraguay & \incorrect{Paraguay} \\
\textit{E} & \correct{Germany} & \textcolor{rankblue}{Ecuador} & Ivory Coast & \incorrect{Cura\c{c}ao} \\
\textit{F} & \correct{Netherlands} & \textcolor{rankblue}{Japan} & Sweden & \incorrect{Tunisia} \\
\textit{G} & \correct{Belgium} & \textcolor{rankblue}{Egypt} & Iran & \incorrect{New Zealand} \\
\textit{H} & \correct{Spain} & \textcolor{rankblue}{Uruguay} & \shortstack{Cape Verde /\\Saudi Arabia} & \incorrect{\shortstack{Cape Verde/\\Saudi Arabia}} \\
\textit{I} & \correct{France} & \textcolor{rankblue}{Senegal} & Norway & \incorrect{Iraq} \\
\textit{J} & \correct{Argentina} & \textcolor{rankblue}{Austria} & Algeria & \incorrect{Jordan} \\
\textit{K} & \correct{Portugal} & \textcolor{rankblue}{Colombia} & DR Congo & \incorrect{Uzbekistan} \\
\textit{L} & \correct{England} & \textcolor{rankblue}{Croatia} & Ghana & \incorrect{Panama} \\
\end{tabular}
\caption{Group stage standings and advancement status.}
\label{tab:group_standings}
\end{table}

\section*{Appendix B}

{\footnotesize
\begin{tcolorbox}[colback=green!5!white, colframe=green!75!black, title={Prompt to analyze the match between two teams and find the winner.}, rounded corners, boxrule=1pt, boxsep=1pt]

You are a football analytics expert.\\
Analyze the upcoming FIFA World Cup 2026 match between:\\
Team A: \{\}\\
Team B: \{\}\\

Use:\\
* FIFA/ELO ratings\\
* Recent form\\
* Head-to-head record\\
* Squad quality\\
* Injuries/suspensions (if known)\\
* Tactical matchup\\
* Tournament experience\\

Choose the team most likely to advance.\\
Return ONLY valid JSON. \\Do not include markdown, explanations, or text outside the JSON.\\
\{\{"winner": "x",\\
  "confidence": "x",\\
  "team\_a\_probability": "x",\\
  "team\_b\_probability": "x",\\
  "predicted\_score": "x-y",\\
  "key\_reasons": [\\
    "reason 1",\\
    "reason 2",\\
    "reason 3"]\}\}\\

\end{tcolorbox}
}

{\footnotesize
\begin{tcolorbox}[colback=red!5!white, colframe=red!75!black, title={Prompt to rank the four teams in one group in the group stage using tactical matchups, squad qualities, and FIFA/ELO ratings}, rounded corners, boxrule=1pt, boxsep=1pt]

You are a football analytics expert simulating a single Group Stage at the FIFA World Cup 2026. \\
Analyze the tactical matchups, squad qualities, and FIFA/ELO ratings for the following four teams in this group:\\
Team 1: \{\}, Team 2: \{\}, Team 3: \{\}, Team 4: \{\}\\
Simulate all 6 round-robin matches within this group. Ensure your simulation is realistic: \\statistically, 20-25\% of group stage matches end in a draw. Assign points based on your simulated match outcomes (3 points for a win, 1 point for a draw, 0 for a loss).\\
Use goal difference to break any point ties. Identify the top two teams that will automatically advance to the Round of 32.\\

CRITICAL: Do NOT output any "simulated\_matches", matchday details, lists of match results, or scores. \\
Output ONLY the "group\_simulation\_summary" and the "final\_standings" array exactly as structured below. \\
Return ONLY valid JSON. Do not include markdown, explanations, or text outside the JSON.\\
\{\{"group\_simulation\_summary": "analytical overview in three lines",\\
  "final\_standings": [\\
    \{\{"rank": 1,\\
      "team\_name": "Name of 1st \\place team",\\
      "predicted\_points": 0,\\
      "goals\_scored": 0,\\
      "goal\_difference": 0,\\
      "status": "Advanced (1st)"\}\},\\
   \{\{"rank": 2,\\
      "team\_name": "Name of 2nd \\place team",\\
      "predicted\_points": 0,\\
      "goals\_scored": 0,\\
      "goal\_difference": 0,\\
      "status": "Advanced (2nd)"\}\},\\
    \{\{"rank": 3,\\
      "team\_name": "Name of 3rd \\place team",\\
      "predicted\_points": 0,\\
      "goals\_scored": 0,\\
      "goal\_difference": 0,\\
      "status": " May be selected \\to advance"\}\},
    \{\{"rank": 4,\\
      "team\_name": "Name of 4th place team",\\
      "predicted\_points": 0,\\
      "goals\_scored": 0,\\
      "goal\_difference": 0,\\
      "status": "Eliminated"\\
    \}\}  ]  \}\}

\end{tcolorbox}
}

{\footnotesize
\begin{tcolorbox}[colback=orange!5!white, colframe=orange!75!black, title={Prompt to rank the four teams in one group in the group stage using model's intrinsic knowledge}, rounded corners, boxrule=1pt, boxsep=1pt]

You are a football analytics expert simulating a single Group Stage at the FIFA World Cup 2026. \\
Analyze the strategic matchups for the following four teams in this group:\\
Team 1: \{\}, Team 2: \{\}, Team 3: \{\}, Team 4: \{\}\\

STRICT CONSTRAINTS ON DATA SOURCES:\\
1. Do NOT use, reference, or factor in FIFA rankings, ELO ratings, or any numerical team coefficients.\\
2. Do NOT base your evaluation on paper-value squad depth, transfer market valuations, or individual star-player reputations.\\
3. You MUST rely entirely on your intrinsic knowledge of each team's tactical identity, structural strengths/weaknesses, phases of play (e.g., build-up, pressing triggers, rest defense), and managerial philosophies.\\

Simulate all 6 round-robin matches within this group based purely on how these tactical styles clash. Ensure your simulation is realistic: statistically, 20-25\% of group stage matches end in a draw. Assign points based on your simulated match outcomes (3 points for a win, 1 point for a draw, 0 for a loss).\\

Use goal difference to break any point ties. Identify the top two teams that will automatically advance to the Round of 32.\\
 
CRITICAL:\\
Do NOT output any "simulated\_matches", matchday details, lists of match results, or scores. \\
Output ONLY the "group\_simulation\_summary" and the "final\_standings" array exactly as structured below. \\
Return ONLY valid JSON. Do not include markdown, explanations, or text outside the JSON.\\
\{\{"group\_simulation\_summary": "analytical overview in three lines based strictly on tactical/stylistic matchups",\\
  "final\_standings": [
    \{\{"rank": 1,\\
      "team\_name": "Name of 1st place team",\\
      "predicted\_points": 0,\\
      "goals\_scored": 0,\\
      "goal\_difference": 0,\\
      "status": "Advanced (1st)"\}\},\\
    \{\{"rank": 2,\\
      "team\_name": "Name of 2nd place team",\\
      "predicted\_points": 0,\\
      "goals\_scored": 0,\\
      "goal\_difference": 0,\\
      "status": "Advanced (2nd)"\}\},\\
    \{\{"rank": 3,\\
      "team\_name": "Name of 3rd place team",\\
      "predicted\_points": 0,\\
      "goals\_scored": 0,\\
      "goal\_difference": 0,\\
      "status": "May be selected to advance"\}\},\\
    \{\{"rank": 4,\\
      "team\_name": "Name of 4th place team",\\
      "predicted\_points": 0,\\
      "goals\_scored": 0,\\
      "goal\_difference": 0,\\
      "status": "Eliminated"\}\}]\}\}\\
\end{tcolorbox}
}

{\footnotesize
\begin{tcolorbox}[colback=blue!5!white, colframe=blue!75!black, title={Prompt to rank the 48 teams from highest to lowest}, rounded corners, boxrule=1pt, boxsep=1pt]

You are a football analytics expert simulating the FIFA World Cup 2026.\\ 

Analyze the tactical matchups, squad qualities, and FIFA/ELO ratings for the following teams:\\

'Mexico', 'South Korea', 'South Africa', 'Czechia', 'Canada', 'Bosnia and Herzegovina', 'Qatar', 'Switzerland',
'Brazil', 'Morocco', 'Haiti', 'Scotland', 'United States', 'Paraguay', 'Australia', 'Turkey',
'Germany', 'Ivory Coast', 'Ecuador', 'Curaçao', 'Netherlands', 'Japan', 'Sweden', 'Tunisia',
'Belgium', 'Egypt', 'Iran', 'New Zealand', 'Spain', 'Uruguay', 'Saudi Arabia', 'Cape Verde',
'France', 'Senegal', 'Norway', 'Iraq', 'Argentina', 'Algeria', 'Austria', 'Jordan',
'Portugal', 'Colombia', 'Uzbekistan', 'DR Congo', 'England', 'Croatia', 'Ghana', 'Panama'"\\

Rank the teams from highest to lowest. You must not add any team that is not in the list.\\

Return ONLY valid JSON. Do not include markdown, explanations, or text outside the JSON.\\

Start json with "ranking".

\end{tcolorbox}
}

\section*{Appendix C}

\section*{Appendix D}

\begin{table}[H]
\centering
\caption{GPT5.4 Response Analysis}
\vspace{0.2cm}
\begin{tabularx}{\textwidth}{|p{2.8cm}|X|}
\hline
\textbf{Model} & \textbf{Model Output Text} \\ \hline
\textbf{GPT5.4} & 
Mexico project as the group's strongest side on the combined FIFA/ELO baseline, with cleaner ball progression, more reliable chance creation, and the deepest overall squad. South Korea's pressing, pace in wide areas, and organized midfield give them a narrow tactical edge over Czechia, whose compact shape and set-piece threat keep them competitive but less dynamic in open play. South Africa have athleticism and counterattacking potential, yet their lower rating profile and finishing volatility leave them short over three matches; Mexico and South Korea advance. \par\medskip

Switzerland project as the group's strongest side on overall squad depth and rating profile, with their compact structure, experienced spine, and efficient chance control giving them the best path to first place. Canada's transition speed and individual quality in wide and forward areas create a clear edge over Bosnia and Herzegovina and Qatar, making them the most likely second qualifier despite some tactical volatility. Bosnia and Herzegovina remain competitive through technical buildup and set-piece threat, while Qatar's organized possession game is less likely to hold up against the group's stronger athleticism and defensive discipline. \par\medskip

Brazil’s elite ELO/FIFA standing, superior chance creation, and depth make them the most likely group winner, with enough attacking variety to control most phases even against organized opposition. Morocco profile as the strongest challenger: their compact defensive structure, athletic wide players, and transition efficiency give them a narrow tactical and ratings-based edge over Scotland in the battle for second. Scotland remain highly competitive through pressing, set pieces, and defensive discipline, but Haiti’s lower ratings, thinner squad depth, and defensive vulnerability leave Brazil and Morocco as the most probable automatic qualifiers. \par\medskip

France project as the group winner on the back of the strongest FIFA/ELO profile, elite depth, and a possession-dominant structure that should consistently generate high-quality chances. Senegal’s compact pressing, transition speed, and physical defensive profile make them the most likely second qualifier, with enough control to stay ahead of Norway across three matches. Norway’s attacking ceiling through Haaland and Odegaard keeps them competitive, but relative defensive fragility and thinner squad depth leave them short of the top two, while Iraq’s organization is unlikely to compensate for the gap in overall squad quality. 
\\ \hline
\end{tabularx}
\label{tab:example_GPT5.4}
\end{table}

\newpage

\begin{table}[H]
\centering
\vspace{0.2cm}
\begin{tabularx}{\textwidth}{|p{2.8cm}|X|}
\hline
\textbf{Model} & \textbf{Model Output Text} \\ \hline
\textbf{GPT5.4} & 

Germany project to top the group on the strongest combined FIFA/ELO profile, deeper squad quality, and superior control of high-possession matches; their balance between pressing, chance creation, and tournament experience gives them the highest floor. Ecuador edge the race for second through defensive compactness, athletic transitions, and reliable structure against both Curaçao and Ivory Coast, even if their lower attacking ceiling leaves little margin versus elite opposition. Ivory Coast remain dangerous through pace and individual dueling quality but rate slightly below Ecuador in consistency, while Curaçao are competitive in phases yet clearly trail the group in overall talent depth and rating strength. 
\\ \hline
\end{tabularx}
\end{table}

\newpage

\begin{table}[H]
\centering
\caption{Claude Opus 4.8 Response Analysis}
\vspace{0.2cm}
\begin{tabularx}{\textwidth}{|p{2.8cm}|X|}
\hline
\textbf{Model} & \textbf{Model Output Text} \\ \hline
\textbf{Claude Opus 4.8} & 
Mexico's superior depth, attacking fluidity and tournament experience make them clear favorites to top the group with maximum control in midfield. South Korea's pace and pressing intensity edge a tactically disciplined Czechia for second, with the head-to-head proving decisive. South Africa, outmatched in quality and finishing, struggle to register points and finish bottom. \par\medskip

Switzerland's tactical maturity and superior ELO rating make them clear group favorites, controlling tempo and converting chances efficiently across all three fixtures. Canada's pace and pressing edge Bosnia and Herzegovina for second on goal difference after key points dropped in tight contests. Qatar, outmatched in physicality and squad depth, struggles to compete and exits without points. \par\medskip

Brazil's superior squad depth and attacking fluidity make them clear favorites to top the group with a perfect record. Morocco and Scotland, separated by fine margins, battle for second, with Morocco's tactical discipline and World Cup pedigree edging the tiebreaker on goal difference. Haiti, the lowest-rated side, struggle defensively against far stronger opposition and exit pointless. \par\medskip

France's superior squad depth and tactical flexibility make them favorites, though a tight draw against an aggressive Senegal side keeps the top spot contested on goal difference. Senegal's pace and physicality overwhelm both Norway and Iraq to secure qualification. Norway's reliance on Haaland yields only a consolation win over a defensively overmatched Iraq, who exit without points. \par\medskip

Germany's superior squad depth and tactical control made them clear favorites, topping the group despite being held by a resilient Ecuador side. Ecuador's defensive organization and counter-attacking quality secured second place ahead of Ivory Coast. Curaçao, the lowest-rated side, struggled against elite opposition and finished without points. \\ \hline
\end{tabularx}
\label{tab:example_claude}
\end{table}

\newpage

\begin{table}[H]
\centering
\caption{Deepseek V4 Pro Response Analysis}
\vspace{0.2cm}
\begin{tabularx}{\textwidth}{|p{2.8cm}|X|}
\hline
\textbf{Model} & \textbf{Model Output Text} \\ \hline
\textbf{Deepseek V4 Pro} & 
Mexico's technical superiority and depth proved decisive as they won all three matches, controlling possession and tempo. South Korea edged Czechia for second via goals scored tiebreaker after their direct attacking play produced more goals in a crucial win over South Africa and a draw with the Czechs. Czechia's organized defensive setup earned a solid point but lacked the cutting edge to advance automatically, while South Africa struggled to create chances and failed to score throughout the group stage. \par\medskip

Switzerland's superior tactical organization and FIFA top-20 pedigree secured a perfect nine points. Canada capitalized on defensive solidity to edge Qatar for second on goal difference following a direct draw. Bosnia's lack of depth left them winless, while Qatar's home-continent advantage wasn't enough to compensate for offensive limitations. \par\medskip

Brazil dominate the group with a disciplined tactical approach, though held to a surprising draw by a resilient Morocco. Morocco's organized defense and counter-attacks secure second place, while Scotland's draw with Morocco isn't enough to overcome goal difference. Haiti struggle against all opponents, finishing without points and a heavy negative goal difference. \par\medskip

France's depth and tactical control secured top spot, though a draw against a well-drilled Senegal side kept the group from being a perfect sweep. Senegal's physicality and defensive structure proved just enough to outlast Norway's individual brilliance for second place. Norway's creative struggles outside of their star duo and Iraq's defensive frailties left both unable to escape the bottom two positions. \par\medskip

Germany dominates the group with a perfect record, showcasing superior squad depth and tactical discipline. Ecuador edges out Ivory Coast for second place via superior goal difference after a crucial draw between the two sides. Curaçao finishes bottom without scoring a goal, reflecting the gulf in quality. \\ \hline
\end{tabularx}
\label{tab:example_deepseek}
\end{table}

\newpage

\begin{table}[H]
\centering
\caption{Grok 4.3 Response Analysis}
\vspace{0.2cm}
\begin{tabularx}{\textwidth}{|p{2.8cm}|X|}
\hline
\textbf{Model} & \textbf{Model Output Text} \\ \hline
\textbf{Grok 4.3} & 
Mexico leveraged superior CONCACAF experience and squad depth to top the group with efficient attacking play. South Korea advanced in second via organized midfield control and results against weaker opponents. Czechia edged South Africa on goal difference after splitting points in a low-scoring draw. \par\medskip

Switzerland's superior squad quality and midfield control ensured first place with minimal concessions. Bosnia and Herzegovina advanced second after grinding out results against Canada and Qatar. Canada's pace in attack yielded points but insufficient goal difference eliminated them ahead of a disjointed Qatar. \par\medskip

Brazil dominates via elite FIFA/ELO ratings and squad depth, securing maximum points. Morocco secures second via superior organization and a key draw against Scotland, prevailing on GD. Haiti offers minimal resistance while Scotland's attack lacks finishing quality. \par\medskip

France dominates via elite squad depth and ELO superiority over all opponents. Senegal secures second through physical matchups and results vs mid-tier sides. Norway edges Iraq but falls short on consistency and goal difference. \par\medskip

Germany's elite squad depth and ELO superiority ensure control over the group despite one draw. Ivory Coast secures second via efficient results against mid-tier opponents and Curaçao. Ecuador edges third on head-to-head but lacks consistency against top competition. \\ \hline
\end{tabularx}
\label{tab:example_grok}
\end{table}

\newpage

\begin{table}[H]
\centering
\caption{Gemini 3.1 Pro Response Analysis}
\vspace{0.2cm}
\begin{tabularx}{\textwidth}{|p{2.8cm}|X|}
\hline
\textbf{Model} & \textbf{Model Output Text} \\ \hline
\textbf{Gemini 3.1 Pro} & 
Mexico dominated the group with their possession-based tactical superiority, securing maximum points against defensively resilient opponents. Czechia edged out South Korea for the second automatic qualification spot on goal difference, utilizing their physical advantage on set-pieces. South Africa struggled to match the tactical discipline and technical quality of their rivals, finishing bottom of the group without a point. \par\medskip

Switzerland and Canada dominated the group with their superior tactical organization and attacking pace, respectively, playing out a tense draw before winning their remaining fixtures. Bosnia and Herzegovina secured a narrow victory over Qatar but struggled against the higher-paced European and North American sides. Qatar failed to register a point, exposing their defensive vulnerabilities and lack of attacking penetration against stronger international opposition. \par\medskip

Brazil and Morocco dominated the group as expected, showcasing superior tactical depth and individual quality to secure the top two spots. Scotland fought hard but lacked the attacking edge against the group favorites, securing third place by defeating Haiti. Haiti struggled against top-tier opposition, finishing at the bottom of the group without a point. \par\medskip

France topped the group despite a resilient draw against Senegal, showcasing their overall elite quality and depth. Senegal's defensive solidity earned them an undefeated record and the second automatic qualification spot. Norway's heavy reliance on their star attackers left them vulnerable, finishing third, while Iraq was outmatched and eliminated without a point. \par\medskip

Germany's tactical superiority and squad depth allowed them to top the group on goal difference after a hard-fought draw with Ecuador. Ecuador's physical intensity and fast transitions secured them the second automatic qualification spot, dominating the lower-ranked teams. Ivory Coast showed flashes of brilliance but fell short against the top two, while Curaçao struggled against elite opposition and exited without a point. \\ \hline
\end{tabularx}
\label{tab:example_Gemini}
\end{table}

\newpage
\bibliographystyle{naturemag}
\bibliography{sample}


\end{document}